\documentclass[letterpaper]{article} 
\usepackage[preprint]{aaai2027}  
\usepackage[hyphens]{url}  
\usepackage{graphicx} 
\usepackage{natbib}  
\usepackage{caption} 
\usepackage{amsmath}
\usepackage{amssymb}
\usepackage{booktabs}
\usepackage{tikz}
\usetikzlibrary{arrows.meta,positioning,calc}
\definecolor{spineblue}{RGB}{74,106,138}
\definecolor{trainorange}{RGB}{192,80,0}
\definecolor{loopgreen}{RGB}{55,118,59}

\title{Note to Self: Grounded Entity Memory for Conversational ASR}
\author{
    Shanil Puri\textsuperscript{\rm 1}\corresponding,
    Woojeong Jin\textsuperscript{\rm 1}\corresponding,
    Yashish M. Siriwardena\textsuperscript{\rm 1},
    Cindy Tseng\textsuperscript{\rm 1},
    Jayadev Billa\textsuperscript{\rm 1},\\
    Tanmay Laud\textsuperscript{\rm 1},
    Mufan Sang\textsuperscript{\rm 1}\thanks{Work done while at Hippocratic AI.},
    Shinji Watanabe\textsuperscript{\rm 2},
    Subhabrata Mukherjee\textsuperscript{\rm 1}
}
\affiliations{
    \textsuperscript{\rm 1}Hippocratic AI\quad
    \textsuperscript{\rm 2}Language Technologies Institute, Carnegie Mellon University\\
    \{shanil, woojeong, yashish, cindy.tseng, jayadev.billa, tanmay, subho\}@hippocraticai.com\\
    swatanab@andrew.cmu.edu
}

\begin{document}
\maketitle

\begin{abstract}
Human listeners adapt to a conversation's recurring vocabulary as a call
unfolds; ASR systems do not. Conversational ASR is open-world: useful entities
are not known in advance and new ones appear during a call. Existing text
biasing assumes a finite, pre-specified vocabulary or trusted history within a
bounded context window, while feeding back a recognizer's own transcripts
propagates errors and degrades recognition. We introduce open-vocabulary
\emph{hypothesis-written memory} (HWM), a grounded entity store in the shared
text--audio embedding space of a frozen speech--LLM recognizer. HWM writes
entities extracted from its own ASR hypotheses as soft tokens; a lightweight
retrieval head queries the store with projected audio and injects matching
entries to guide decoding. No preknown vocabulary or ground truth is needed, and
one mechanism serves both batch and chunk-streaming inference.
Because retrieval is keyed by sound, the memory adapts the frozen recognizer to
the conversation's vocabulary, with acoustic queries offering suggestive
tolerance to variation in how entries are spoken.
On the primary TRADE backbone, HWM achieves lower WER point estimates than the
no-context floor in every evaluated cell ($p<0.001$ under conversation- or
recording-level paired bootstrap across Fisher, AgentCalls, and the 15 unseen
TEDLIUM talks), delivering 13.1--14.6\% relative WER reduction (WERR) in batch
and 27.0--29.0\% WERR relative to the streaming floor (recovering 76--84\% of
the chunking penalty relative to the offline floor) on Fisher, 4.3--6.0\% WERR
on AgentCalls, and 12.7\% batch / 14.6\% streaming WERR on clean TEDLIUM.
On a structurally different public frozen recognizer (Canary-Qwen-2.5B), HWM
achieves lower point-estimate WER in all eight evaluated cells (statistically
significant in six), retaining roughly half of the read gain on AgentCalls. Where one side of a conversation is known,
as with a voice agent's own turns, a co-trained text adaptor adds further gains.
\end{abstract}

\section{Introduction}
\label{sec:intro}

Ten minutes into a phone call, a human listener has adapted to the caller's
recurring vocabulary; production ASR has not.
Entities that carry most of a conversation's task value (names,
medications, account identifiers) are the tokens a recognizer is most likely
to miss, and a speaker-specific term introduced at minute one remains out of
domain at minute ten.

Previous work supplies the missing context almost exclusively as text, either a
biasing list steered into decoding via shallow fusion \cite{zhao2019shallow},
context encoders \cite{pundak2018deep,le2021deep}, or adapters \cite{sathyendra2022contextual}, or a transcript of previous turns conditioning the decoder \cite{kim2018dialog,hori2020longcontext,radford2022whisper}. Both presuppose ground truth in the form of a curated list or correctly transcribed prior turns.

In inference, neither exists. Conversational ASR is therefore an
\emph{open-world} contextualization problem, where entities cannot
be pre-enumerated and new ones emerge during a call, while
text biasing assumes a preknown vocabulary and prior-transcript prompting is
context-window bounded and unreliable.
Prior dialogue is available only through the recognizer's own imperfect
hypotheses, except for a voice agent's own turns. We quantify this cost on
identical audio: ground-truth prior-turn text yields only 1\% relative WER
reduction (WERR) on clean AgentCalls speech (10\% under 10\,dB noise,
Table~\ref{tab:main}), and replacing it with the system's own transcript never
helps significantly and turns harmful off-genre, an instability also reported
for Whisper \cite{radford2022whisper}. Trained context-length limits similarly
restrict multi-utterance audio concatenation, which induces deletions on long
prefixes (\S\ref{sec:results}).

We let a recognizer remember the conversation in its own representation space via \emph{hypothesis-written memory} (HWM): each decoded hypothesis populates the store online as soft tokens, current audio retrieves from it, and selected entries are read as soft tokens. Thus HWM requires neither a preknown vocabulary nor ground-truth prior turns. Each module targets a distinct bottleneck: self-writing avoids a fixed vocabulary, acoustic retrieval avoids trusting error-prone transcript text, and a fixed read budget keeps context bounded. We formulate the method at the audio--text embedding space shared by decoder-based speech--LLMs, train the memory modules under the recognizer's native ASR loss, and remain agnostic to the acoustic encoder, decoder LLM, and ASR head (\S\ref{sec:method}). A backbone supporting chunked decoding can reuse the same mechanism in streaming mode.

Primary experiments use TRADE \cite{tang2026trade}, a frozen
conversational speech--LLM supporting batch and streaming decoding from
the same checkpoint, and the method is re-instantiated on frozen public
Canary-Qwen-2.5B (\S\ref{sec:crosssub}). While acoustic queries can
suggestively match pronunciation variants across speakers or accents, what we
demonstrate directly is adaptation to a conversation's recurring vocabulary;
isolating pronunciation adaptation and storing acoustic payloads remain future
work. The memory pathway trains 4.5M parameters ($\le$7.7M with the tuned-text
control adaptor of \S\ref{sec:compose}), leaving all backbone weights frozen.

Our contributions are:
\begin{itemize}\setlength\itemsep{0.1em}
\item We introduce a compact read--retrieve--write memory operating in a
frozen recognizer's latent space without a preknown vocabulary or
ground-truth context.
\item Controlled comparisons separate content from channel: learned latent
injection approaches ground-truth performance, while hypothesis-text feedback
and matched-content text injection fail to transfer.
\item The deployable loop improves batch and streaming recognition, beats
training-free past-audio multi-utterance decoding, transfers to an unseen
genre, and reproduces on a public frozen recognizer.
\end{itemize}

\section{Related work}
\label{sec:related}

\subsubsection{Contextual Biasing:} Contextual biasing improves rare-word recognition by
steering decoding toward an externally supplied phrase list, via shallow
fusion \cite{zhao2019shallow}, attention-based deep context \cite{pundak2018deep,le2021deep}, or contextual adapters \cite{sathyendra2022contextual}. Recent
work retrieves candidates from supplied vocabularies of up to 200k entries
using separately pretrained audio--text encoders \cite{gong2025brasr}, retrieves phonetically similar entities from a personal database as prompt text \cite{lei2024phonetic}, or builds speech-enriched memory via synthesized speech over a word dictionary in CTC/RNN-T models \cite{mittal2023prism}. These methods assume a closed, pre-specified vocabulary and typically inject text within context-window bounds. In contrast, HWM constructs an open inventory online from its own hypotheses, decouples store capacity from the fixed injection budget, and queries entries acoustically inside the frozen recognizer's latent space.

\subsubsection{Conversation History (Text and Acoustic):} Dialog-context ASR \cite{kim2018dialog}, long-context transformers \cite{hori2020longcontext}, and Whisper prompting \cite{radford2022whisper} condition the decoder on prior transcripts, presupposing accurate history and degrading on self-generated transcripts. MARS \cite{mu2026mars} retrieves prior speech and hypothesis segments as multi-modal LLM context, still inheriting transcript errors and context growth. Wei et al.\ \cite{wei2022acousticcontext} inject cross-modal acoustic history via decoder attention, which requires retraining the recognizer at compute growing with history length. HWM instead keeps the recognizer frozen, stores discrete hypothesis-derived entities, and injects a fixed $K{=}32$ soft-token budget, trading reliance on write hypotheses (\S\ref{sec:limits}) for bounded inference cost.

\subsubsection{Speech-LLMs and Soft-Token Memory:} Coupling an acoustic encoder to an
LLM~\cite{fathullah2024prompting,chen2024salm,tang2024salmonn,chu2024qwen2audio}
embeds audio and text in a shared decoder input space, allowing incoming audio to query text-derived entries directly across architectures (\S\ref{sec:crosssub}). Our external-store design draws on retrieval-augmented generation \cite{lewis2020rag}, nearest-neighbor LMs \cite{khandelwal2020knnlm}, memory networks~\cite{sukhbaatar2015memnet}, and continuous soft tokens for knowledge injection or prompt compression \cite{santos2022knowledgeprompts,wingate2022promptcompression,mu2023gist,chevalier2023autocompressor,bulatov2022rmt,wang2024softknowledgeprompt}. Unlike static or externally supplied memories, HWM closes an open-world conversational ASR loop via self-writing, acoustic retrieval, and soft-token reading.

\section{Proposed method}
\label{sec:method}

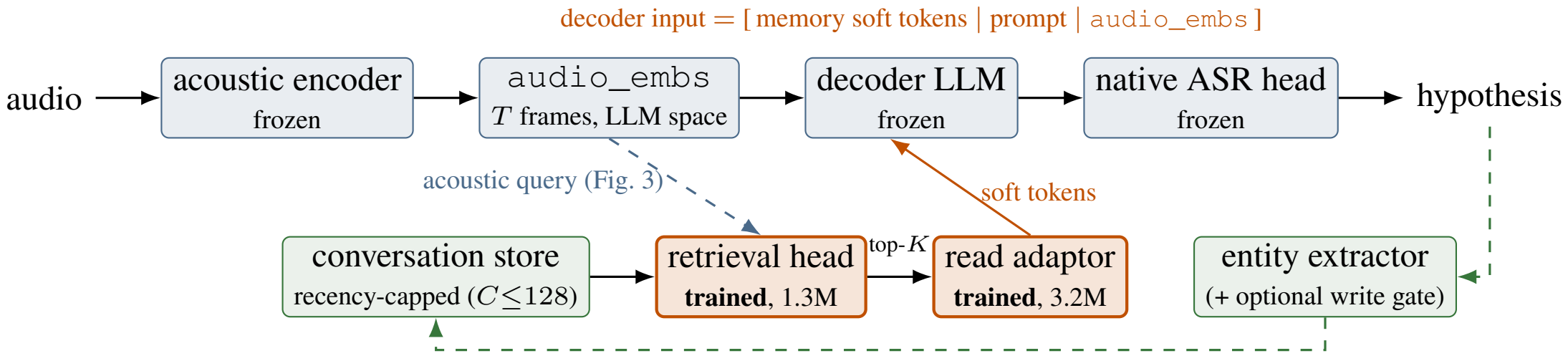
\begin{figure*}[t]
\centering
\begin{tikzpicture}[
  font=\footnotesize,
  box/.style={draw, rounded corners=2pt, align=center, minimum height=2.1em,
              inner xsep=3pt, inner ysep=1.5pt},
  frozen/.style={box, draw=spineblue, fill=spineblue!12},
  trained/.style={box, draw=trainorange, fill=trainorange!15, thick},
  loopbox/.style={box, draw=loopgreen, fill=loopgreen!10},
  arr/.style={-{Latex[length=1.8mm]}, semithick},
  tarr/.style={arr, draw=trainorange},
  qarr/.style={arr, dashed, draw=spineblue},
  warr/.style={arr, dashed, draw=loopgreen},
  node distance=3.5mm and 6mm,
]
\node (audio) {audio};
\node[frozen, right=of audio] (enc) {acoustic encoder\\ \scriptsize frozen};
\node[frozen, right=of enc] (embs) {\texttt{audio\_embs}\\ \scriptsize $T$ frames, LLM space};
\node[frozen, right=of embs] (llm) {decoder LLM\\ \scriptsize frozen};
\node[frozen, right=of llm] (joint) {native ASR head\\ \scriptsize frozen};
\node[right=of joint] (hyp) {hypothesis};
\draw[arr] (audio) -- (enc);
\draw[arr] (enc) -- (embs);
\draw[arr] (embs) -- (llm);
\draw[arr] (llm) -- (joint);
\draw[arr] (joint) -- (hyp);
\node[above=1mm of llm, font=\scriptsize, text=trainorange]
  {decoder input $=$ [\,memory soft tokens $|$ prompt $|$ \texttt{audio\_embs}\,]};
\node[loopbox, below=9mm of embs, xshift=-16mm] (store)
  {conversation store\\ \scriptsize recency-capped ($C{\le}128$)};
\node[trained, right=of store] (retr)
  {retrieval head\\ \scriptsize \textbf{trained}, 1.3M};
\node[trained, right=of retr] (adapt)
  {read adaptor\\ \scriptsize \textbf{trained}, 3.2M};
\node[loopbox, right=of adapt] (extract)
  {entity extractor\\ \scriptsize (+ optional write gate)};
\draw[arr] (store) -- (retr) node[midway, above, font=\scriptsize] {};
\draw[arr] (retr) -- (adapt) node[midway, above=0.6mm, font=\tiny] {top-$K$};
\draw[tarr] (adapt.north) -- ($(llm.south)+(-2mm,0)$)
  node[pos=0.45, right, font=\scriptsize, text=trainorange] {soft tokens};
\draw[qarr] (embs.south) -- (retr.north)
  node[pos=0.45, left, font=\scriptsize, text=spineblue]
  {acoustic query (Fig.~\ref{fig:query})};
\draw[warr] (hyp.south) |- ($(extract.east)+(3mm,0)$) -- (extract.east);
\draw[warr] (extract.south) -- ++(0,-3mm) -| (store.south);
\end{tikzpicture}
\caption{Backbone-agnostic system architecture. Blue, the frozen recognizer
behind the required embedding interface. Orange, the only trained components
(read adaptor and retrieval head, 4.5M parameters in the primary
implementation). Green dashed, the hypothesis-write loop, which populates the store
from the system's own hypotheses and is queried by the incoming audio itself.}
\label{fig:arch}
\end{figure*}

Figure~\ref{fig:arch} shows the design. The three commitments of
\S\ref{sec:intro} become three modules attached at the recognizer interface.
The memory lives in the decoder's audio-text embedding space, so incoming
audio can query it directly. Entities enter as soft tokens through a small
trained read adapter. A trained retrieval head selects the stored entries that
acoustically match the current speech, once per utterance in batch decoding
and again per chunk when the recognizer supports streaming. In deployment, the
store is self-written and the recognizer remains frozen.

\subsection{Recognizer interface and primary instantiation}

Let a frozen recognizer expose text embeddings $E(w)$ and acoustic-frame
embeddings $\mathbf{a}_{1..T}$ in the decoder input space. We require only
that it accept a prepended sequence of continuous embeddings and that its
native differentiable ASR objective train the added modules. The construction
does not require a particular tokenizer, decoder family, or prediction head.

The primary experimental backbone follows the decoder-augmented transducer
design of \citet{tang2026trade}, coupling a 600M FastConformer encoder
\cite{rekesh2023fastconformer} to a Llama-3.2-1B decoder
\cite{grattafiori2024llama3} with LoRA \cite{hu2022lora} and a
token-and-duration transducer head \cite{xu2023tdt}. We use it because one
checkpoint supports both batch and chunk-streaming inference, allowing a
controlled decode-mode comparison without changing model weights.
The frozen audio projection maps encoder frames into the LLM input
space, where the decoder consumes audio and text embeddings together. The
encoder, decoder, LoRA, and prediction head remain frozen for every
experiment. Section~\ref{sec:crosssub} instantiates the same interface on
Canary-Qwen-2.5B, which uses a different tokenizer, decoder, data pipeline,
and native ASR objective.

\subsection{Memory read: entities as soft tokens}
\label{sec:read}

\begin{figure}[t]
\centering
\resizebox{\columnwidth}{!}{%
\begin{tikzpicture}[font=\tiny,
  box/.style={draw, rounded corners=1pt, inner sep=2pt, minimum height=4.6mm, align=center},
  frozen/.style={box, draw=spineblue, fill=spineblue!10},
  trained/.style={box, draw=trainorange, fill=trainorange!15},
  data/.style={box, draw=gray!70, fill=gray!8},
  outp/.style={box, draw=loopgreen, fill=loopgreen!15},
  arr/.style={-{Latex[length=1.3mm]}, semithick}]
\node[anchor=west] at (-0.85,0.55) {(a) read adaptor (3.2M trained)};
\node[data] (ids) at (0,0) {$w_{j,1:L_j}$};
\node[frozen, right=2.2mm of ids] (E) {embed $E$\\(frozen)};
\node[box, right=2.2mm of E] (pool) {mean\\pool};
\node[trained, right=2.2mm of pool] (w1) {$W_1,\ \phi$};
\node[trained, right=2.2mm of w1] (w2) {$W_2$};
\node[trained, right=2.2mm of w2] (seg) {$+\,\mathbf{e}_{\mathrm{seg}}$};
\node[outp, right=2.2mm of seg] (m) {$\mathbf{m}_j$};
\draw[arr] (ids)--(E); \draw[arr] (E)--(pool); \draw[arr] (pool)--(w1);
\draw[arr] (w1)--(w2); \draw[arr] (w2)--(seg); \draw[arr] (seg)--(m);
\node[anchor=west, text=gray] at (4.6,-0.55) {prepended to $X=[\,\mathbf{m}\,;\,\mathbf{p}\,;\,\mathbf{a}\,]$};
\node[anchor=west] at (-0.85,-1.15) {(b) retrieval head (1.3M trained)};
\node[data] (cj) at (0,-1.75) {$\mathbf{c}_{j,1:L_j}$};
\node[data] (at) at (0,-2.6) {$\mathbf{a}_{1:T}$};
\node[trained] (p1) at (1.35,-1.75) {$W_r$, $\ell_2$};
\node[trained] (p2) at (1.35,-2.6) {$W_r$, $\ell_2$};
\draw[arr] (cj)--(p1); \draw[arr] (at)--(p2);
\node[box] (cos) at (2.75,-2.175) {cosine\\$L_j\times T$};
\draw[arr] (p1.east)--(cos.170); \draw[arr] (p2.east)--(cos.190);
\node[box, right=2.2mm of cos] (mx) {LSE over\\frames ($\tau_p$)};
\node[box, right=2.2mm of mx] (mn) {mean over\\subwords};
\node[trained, right=2.2mm of mn] (sc) {$/\tau+b$};
\node[outp, right=2.2mm of sc] (sj) {$s_j$};
\draw[arr] (cos)--(mx); \draw[arr] (mx)--(mn); \draw[arr] (mn)--(sc); \draw[arr] (sc)--(sj);
\draw[dashed, gray] (p1.south) -- (p2.north) node[midway, right=1mm, text=gray] {shared};
\node[anchor=west, text=gray] at (4.6,-3.15) {$\sigma(s_j)$ gates injection; top-$K{=}32$ kept};
\end{tikzpicture}
}
\caption{The two trained modules. (a) The read adaptor maps an entry's
mean-pooled subword embeddings through a two-layer MLP with a segment offset
to the soft token $\mathbf{m}_j$ (Eq.~\ref{eq:read}). (b) The retrieval
head scores entry subwords against audio frames in a shared projection space
(Eq.~\ref{eq:score}).}
\label{fig:heads}
\end{figure}
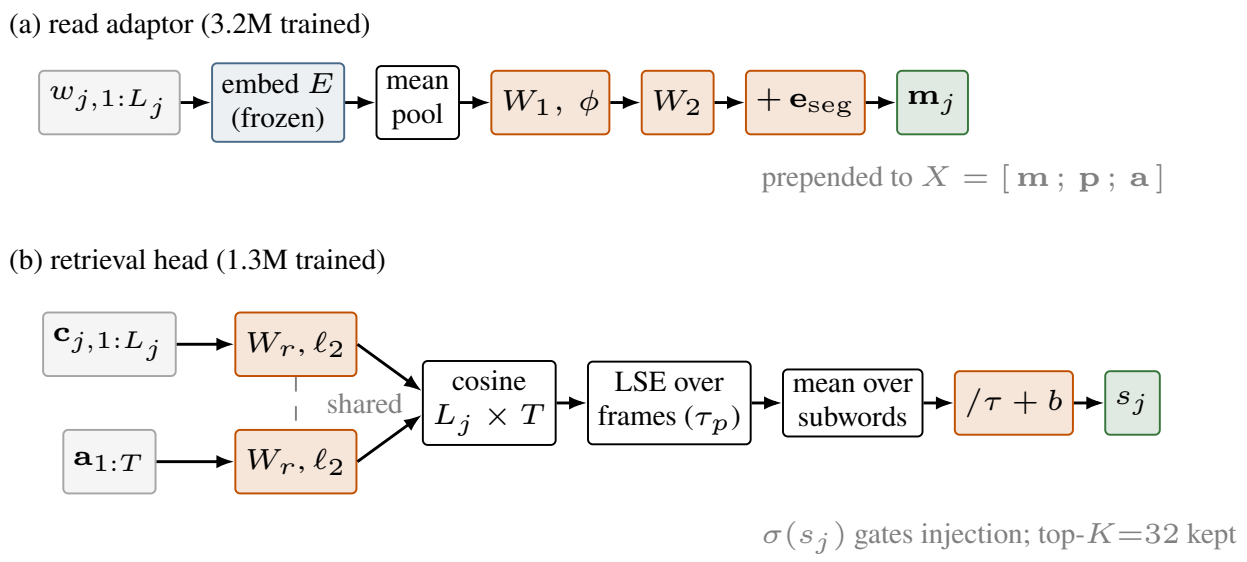

A memory entry $j$ is an entity surface form stored as subword ids
$w_{j,1:L_j}$, where $j$ indexes entries and $L_j$ is the number of subwords
in entry $j$.
In this work, $Ext(\cdot)$ is a lightweight lexical extractor: it lowercases
text, extracts tokens matching \texttt{[a-zA-Z']+} of length $\ge 4$ excluding
$\sim$160 English stop words and conversational fillers (non-strict mode), and
caps entries at $L_j{\le}8$ subwords. A soft token is a learned
vector in the decoder's $d$-dimensional input embedding space, consumed like a token embedding but never produced by the tokenizer. This read path is a content-conditioned form of
prefix/prompt tuning \cite{li2021prefix,lester2021prompt,mousavi2025listen}:
the prefix is computed from selected memory entries rather than learned once
per task. At read time, entry $j$ is embedded by the frozen LLM
input table $E$ and mean-pooled over subwords, and a two-layer adaptor (3.2M
parameters, the only trained component at this stage) maps the pooled
embedding to a soft token with a learned memory-segment offset
(Fig.~\ref{fig:heads}a),
\begin{equation}
\begin{aligned}
\mathbf{c}_j
  &=\tfrac{1}{L_j}\textstyle\sum_{\ell=1}^{L_j}E[w_{j,\ell}],\\
\mathbf{m}_j
  &=W_2\,\phi\!\left(W_1\mathbf{c}_j+\mathbf{b}_1\right)
    +\mathbf{b}_2+\mathbf{e}_{\mathrm{seg}}.
\end{aligned}
\label{eq:read}
\end{equation}
Here $W_1,W_2$ and $\mathbf{b}_1,\mathbf{b}_2$ are the learned adaptor
matrices and biases, and $\phi$ is an elementwise nonlinearity.
$\mathbf{e}_{\mathrm{seg}}\in\mathbb{R}^{d}$ is a learned segment embedding
shared by all entries and trained with the adaptor; it marks the resulting
decoder-space vector as a memory token while $\mathbf{m}_j$ remains
entry-specific.
The decoder then consumes the concatenated sequence
$X=[\,\mathbf{m}_{1..M}\,;\,\mathbf{p}_{1..P}\,;\,\mathbf{a}_{1..T}\,]$,
where $M$ is the number of injected entries, $P$ is the prompt length, and
$T$ is the number of audio frames. The read adaptor trains through the
recognizer's unchanged native objective,
$\mathcal{L}_{\mathrm{ASR}}(y^{*}\,|\,X)$, while all recognizer parameters
remain frozen. For the primary backbone only,
$\mathcal{L}_{\mathrm{ASR}}=
\tfrac12\mathcal{L}_{\mathrm{CE}}+
\tfrac12\mathcal{L}_{\mathrm{TDT}}$; the method does not require this
decomposition, and the Canary reproduction uses that recognizer's native
objective. No memory-specific auxiliary loss is added. Memory is prepended
symmetrically to the input embeddings, attention mask, and (ignored)
targets, so $M{=}0$ reduces $X$ to the base input exactly, and \emph{an
empty memory is bitwise identical to the unmodified model}, verified as a
gate before training. Entities are extracted from each utterance's ground-truth
prior context, prior turns for conversational genres and preceding segments
for single-stream ones (\S\ref{sec:setup}).

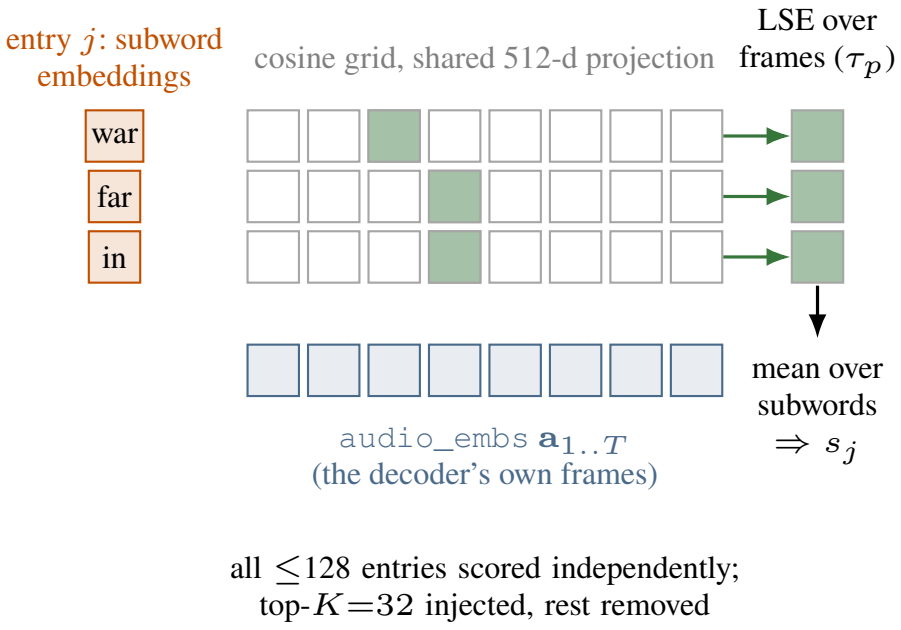
\begin{figure}[t]
\centering
\begin{tikzpicture}[font=\scriptsize,
  cell/.style={draw=gray!70, minimum size=3.4mm, inner sep=0pt},
  hit/.style={cell, fill=loopgreen!45},
  sub/.style={draw=trainorange, fill=trainorange!15, minimum size=3.4mm,
              inner sep=1pt, font=\tiny},
  frm/.style={draw=spineblue, fill=spineblue!12, minimum width=3.4mm,
              minimum height=3.4mm, inner sep=0pt},
  arr/.style={-{Latex[length=1.6mm]}, semithick}]
  \foreach \i/\l in {0/war, 1/far, 2/in}
    \node[sub] (s\i) at (0, -\i*0.40) {\l};
  \node[align=center, font=\tiny, text=trainorange] at (0, 0.50)
    {entry $j$: subword\\embeddings};
  \foreach \i in {0,1,2}
    \foreach \t in {0,...,7}
      \node[cell] (g\i\t) at (1.05+\t*0.40, -\i*0.40) {};
  \node[hit] at (1.05+2*0.40, 0) {};
  \node[hit] at (1.05+3*0.40, -0.40) {};
  \node[hit] at (1.05+3*0.40, -0.80) {};
  \node[font=\tiny, text=gray] at (2.45, 0.50)
    {cosine grid, shared 512-d projection};
  \foreach \t in {0,...,7}
    \node[frm] (f\t) at (1.05+\t*0.40, -1.55) {};
  \node[font=\tiny, text=spineblue, anchor=north, align=center] at (2.45, -1.80)
    {\texttt{audio\_embs} $\mathbf{a}_{1..T}$\\(the decoder's own frames)};
  \foreach \i in {0,1,2} {
    \node[hit] (r\i) at (4.65, -\i*0.40) {};
    \draw[arr, draw=loopgreen] (g\i7.east) -- (r\i.west);
  }
  \node[font=\tiny, align=center, anchor=south] at (4.65, 0.26)
    {LSE over\\frames ($\tau_p$)};
  \draw[arr] (4.65, -0.99) -- (4.65, -1.34);
  \node[font=\tiny, align=center, anchor=north] at (4.65, -1.38)
    {mean over\\subwords\\$\Rightarrow s_j$};
  \node[align=center, font=\tiny, anchor=north, text width=4.6cm] at (2.45, -2.65)
    {all $\le$128 entries scored independently;\\
     top-$K{=}32$ injected, rest removed};
\end{tikzpicture}
\caption{How the store is queried (Eq.~\ref{eq:score}). No query vector is
built. Every stored subword is matched against every audio frame by cosine
similarity, with temperature-controlled log-sum-exp pooling over frames and a
mean over subwords. Scores are per-entry, hence independent of pool size.}
\label{fig:query}
\end{figure}

\subsection{Retrieval: per-subword acoustic matching}
\label{sec:retr}

At inference the store can hold up to $C$ entities (e.g., $C{=}128$) while
injecting at most $K{=}32$ soft tokens, matching TRADE's 200-token context
budget. Store capacity was selected from 32--256 sweeps on evaluation splits
using an earlier three-genre checkpoint, where WER plateaus past 128 entries
(within 0.01 WER of 256 across eviction policies), and validated on a held-out
Fisher dev shard (\S\ref{sec:results}). Tables~\ref{tab:main}--\ref{tab:broad}
evaluate the 32-entry baseline store, while \S\ref{sec:results} also reports
the 128-entry store and 128-candidate retrieval configuration directly.
The retrieval head
scores each candidate against the projected audio frames $\mathbf{a}_{1:T}$, the same frame
sequence the decoder consumes, already in the LLM embedding space (Fig.~\ref{fig:query}).
With a shared projection $W_r$ (Fig.~\ref{fig:heads}b), L2 normalization
$\hat{\mathbf{x}}=\mathbf{x}/\lVert\mathbf{x}\rVert$, and token embeddings
$\mathbf{c}_{j,\ell}=E[w_{j,\ell}]$, entry $j$
with subword embeddings $\mathbf{c}_{j,1:L_j}$ scores
\begin{equation}
s_j=\frac{1}{L_j}\sum_{\ell=1}^{L_j}\!
\frac{\tau_p}{\tau}\operatorname{LSE}_{t=1:T}\!
\left(\frac{\left\langle\widehat{W_r\mathbf{c}_{j,\ell}},
\widehat{W_r\mathbf{a}_t}\right\rangle}{\tau_p}\right)+b,
\label{eq:score}
\end{equation}
where $\operatorname{LSE}_{t=1:T}(z_t)=\log\sum_{t=1}^{T}e^{z_t}$.
The pooling temperature $\tau_p$ controls how closely this time reduction
approximates a maximum, whereas the separate learned temperature $\tau$
calibrates the final entry score as in CLIP~\cite{radford2021clip}. Thus
$s_j$ is one scalar per entry after reducing over frames and averaging
over its $L_j$ subwords (``is every piece of this word heard somewhere?''),
following late-interaction retrieval \cite{khattab2020colbert}. The learned
bias $b$ is initialized so $\sigma(s_j)\approx1$, starting training from full-injection GT-store behavior and learning to suppress irrelevant entries. During training all
candidates are weighted by differentiable $\sigma(s_j)$; at inference the
top-$K{=}32$ entries are injected unweighted (binary selection) and the rest
are removed.
At any decode step or chunk, all candidates are scored over the same $T$
frames, so any frame-count offset shifts all candidates equally and leaves
top-$K$ ranking invariant. In chunk-streaming decoding, each chunk runs a full
decoder prefill with no KV cache carried across chunks, avoiding cache
invalidation whether the memory prefix is computed once per utterance
(Table~\ref{tab:streaming}) or re-selected at chunk boundaries; decode latency
matches the no-memory floor (0.197 vs.\ 0.200\,s/utt on AgentCalls 640\,ms).

\subsubsection{Transcript-Grounded Supervision:} Over each utterance's candidate pool $\mathcal{C}$
with positive set $\mathcal{P}\subseteq\mathcal{C}$ and labels $y_j=1[j\in\mathcal{P}]$, the head minimizes a
multi-positive InfoNCE \cite{oord2018cpc} plus a weighted binary term that calibrates the
absolute scores,
\begin{equation}
\begin{aligned}
\mathcal{L}_{\mathrm{retr}}
={}&-\frac{1}{|\mathcal{P}|}\sum_{j\in\mathcal{P}}
   \log\frac{e^{s_j}}{\sum_{k\in\mathcal{C}}e^{s_k}} \\
   &+\lambda\sum_{j\in\mathcal{C}}
   \mathrm{BCE}\!\left(\sigma(s_j),\,y_j\right),
\end{aligned}
\label{eq:retrloss}
\end{equation}
with $\lambda{=}0.25$ (when $\mathcal{P}{=}\emptyset$, the InfoNCE term is omitted and only the BCE loss applies), while the recognizer's loss flows through
$\tilde{\mathbf{m}}_j=\sigma(s_j)\mathbf{m}_j$. The
decisive design choice is the positive set $\mathcal{P}$.
Labeling all prior-context entities as positives gives contradictory
evidence, since unrepeated entities share the same absent acoustic evidence
as distractors with opposite labels, stalling recall@32 near chance (0.63
after 6k steps). Restricting $\mathcal{P}$ to transcript-present entries
reaches 0.99 recall within 850 steps. InfoNCE cancels per-utterance length
offsets on relative ranking, while BCE pins the absolute scale.

\subsection{The closed loop: hypothesis-written memory}
\label{sec:selfwrites}

In deployment no ground-truth context exists (Fig.~\ref{fig:arch}, green loop).
The system processes a conversation in order, and after decoding utterance
$t$ it updates the store from its own hypothesis $\hat{y}_t$,
\begin{equation}
\mathcal{S}_t=\mathrm{tail}_{C}\!\Big(\mathcal{S}_{t-1}\,\Vert\,
\big[\,e\in Ext(\hat{y}_t)\;:\;n_t(e)\geq\tau_w\,\big]\Big),
\label{eq:write}
\end{equation}
where $Ext(\cdot)$ extracts content terms, $n_t(e)$ counts decoded utterances
up to turn $t$ mentioning $e$, and $\mathrm{tail}_{C}$ keeps the most recent
$C$ distinct entries. Utterance $t{+}1$ retrieves from $\mathcal{S}_t$, with no
ground truth entering the loop. All reported HWM runs use $\tau_w{=}1$ by
default; setting $\tau_w{=}2$ provides an optional repetition gate that
suppresses one-off misrecognitions at the cost of delaying writes until a
term's second mention (which may occur multiple utterances later).

\subsection{Composing memory with prompt text}
\label{sec:compose}

Prompt-text composition is an optional extension. The primary backbone
exposes a prompt-text context channel
from its pretraining, so both channels can coexist at decode time,
$X=[\,\mathbf{m}_{1..M}\,;\,\mathbf{k}\,;\,\mathbf{p}\,;\,\mathbf{a}\,]$,
where $\mathbf{k}$ tokenizes the entity inventory as text. Presented together
zero-shot, a combination the adaptor never saw, they fail badly
(\S\ref{sec:results}). We study two remedies.
Read-adaptor co-training fine-tunes the read adaptor with the text channel
present on half the training utterances, giving one checkpoint with
memory-only and joint modes. Joint co-training adds a parameter-matched
residual adaptor on the prompt-text embeddings
($\mathbf{p}'{=}\mathbf{p}+g(\mathbf{p})$, zero-initialized, an exact no-op
at start), trained under the read adaptor's recipe, and then fine-tunes both
adaptors together from their merged weights. Each channel gets a trained
pathway (complementarity tested in \S\ref{sec:results}).

\section{Experimental setup}
\label{sec:setup}

We evaluate the method along four axes: context availability (from
ground truth to retrieval from a ground-truth-written store to HWM),
injection channel (prompt text, tuned text, soft-token memory, and
trie-based shallow fusion), generalization across genre distance,
and transfer between two architecturally different frozen speech--LLMs
(\S\ref{sec:crosssub}). On the primary TRADE backbone (\S\ref{sec:method}),
a unified six-genre checkpoint is trained on Fisher \cite{cieri2004fisher},
real agent--patient calls, conversational web video \cite{li2023yodas},
Earnings22 \cite{delrio2022earnings22}, GigaSpeech \cite{chen2021gigaspeech},
and AMI \cite{carletta2005ami}. We evaluate on held-out Fisher (78
conversations, 12,000 utterances, 12.71\,h utterance audio), a disjoint
agent--patient split denoted \emph{AgentCalls} (582 calls, 16,000 utterances,
14.95\,h utterance audio, mean 27.5 turns/call, 3.36\,s/utt, 1.52 entities/utt),
held-out Earnings22 recordings (6 recordings, 2,741 utterances), and TEDLIUM
\cite{hernandez2018tedlium3} (15 talks, 1,155 utterances), a genre excluded
from adaptor training. All four sets are evaluated offline on both clean and
10\,dB SNR audio; chunked streaming is evaluated on clean speech (noisy
streaming is left to future work). Section~\ref{sec:crosssub} uses frozen
Canary-Qwen-2.5B (offline only).

Every comparison is bracketed by a no-context baseline (the floor) and
ground-truth references (Table~\ref{tab:taxonomy}). GT-store memory feeds the
read pathway the full ground-truth entity inventory; retrieved memory selects
from a ground-truth store, isolating retrieval error; HWM exposes both write
and retrieval errors. An arm is deployable (\textbf{[D]}) only if it uses no
ground truth unavailable at inference. Trie-based shallow fusion
\cite{zhao2019shallow} is tuned on a development split over the GT or HWM
inventory. While the unified six-genre checkpoint powers the floor, memory,
tuned-text, GT-joint, and agent-text arms across Tables~\ref{tab:main}--\ref{tab:broad},
hypothesis-text, shallow-fusion, and Table~\ref{tab:broad}'s \emph{joint (HWM+agent)}
arms come from earlier single-head or merged checkpoints as noted in
Table~\ref{tab:taxonomy}.

We report WER and $\Delta$WER relative to the no-context floor ($\mathrm{WER}-\mathrm{WER}_{\mathrm{floor}}$). Because our training runs use a single seed per backbone, uncertainty is quantified via paired bootstrap (10k resamples) at the conversation or recording level (78 Fisher, 582 AgentCalls, 15 TEDLIUM, 6 Earnings22), respecting HWM's sequential dependence (utterance-level resampling is additionally noted for Table~\ref{tab:crosssub} and hypothesis-text arms). When the 95\% CI of a difference crosses zero, no statistically significant difference is claimed. At matched decoding settings, memory arms add negligible overhead ($0.124$ vs.\ $0.122$\,s/utt offline and $0.197$ vs.\ $0.200$\,s/utt at 640\,ms streaming on AgentCalls). Full per-cell tables and breakdowns appear in Appendices~\ref{sec:app_setup}--\ref{sec:app_analyses}.

\begin{table}[t]
\centering
\caption{Arm taxonomy, deployability (\textbf{[D]}), and checkpoint provenance.
Unified $=$ six-genre co-trained checkpoint; merged/3G $=$ earlier three-genre
or single-head checkpoints.}
\label{tab:taxonomy}
\scriptsize
\setlength{\tabcolsep}{1.5pt}
\begin{tabular}{lllll}
\toprule
Arm & Context source & Channel & [D] & Checkpoint \\
\midrule
No context (floor) & none & -- & \checkmark & Unified \\
Raw / adapted hyp.\ text & prior hyps & prompt / tuned & \checkmark & 3G / merged \\
Shallow fusion (GT / HWM) & GT / HWM inv. & trie logits & --/\checkmark & Merged \\
Raw / tuned text (GT) & GT prior turns & prompt / tuned & -- & 3G / Unified \\
GT-store / retrieved mem. & GT entities & soft tokens & -- & Unified \\
HWM & prior hyps & soft tokens & \checkmark & Unified \\
Joint (GT) / agent-text & GT / HWM+agent & mem + tuned & --/\checkmark & Unified \\
Joint (HWM+agent) & HWM+agent & mem + tuned & \checkmark\textsuperscript{a} & Merged \\
\bottomrule
\end{tabular}
\\[1pt]
\raggedright\scriptsize\textsuperscript{a}Deployable when agent-side turns are known at inference (voice-agent calls).
\end{table}

\section{Results}
\label{sec:results}

Unless otherwise noted in Table~\ref{tab:taxonomy}, results use the unified
six-genre checkpoint (\S\ref{sec:setup}), where each arm is an inference mode of that model. We first evaluate in-genre splits (Fisher, AgentCalls, Tables~\ref{tab:main}--\ref{tab:streaming}), then extend across the genre-distance ladder (\S\ref{sec:broad}) and to a second public backbone (\S\ref{sec:crosssub}).

\begin{table}[t]
\centering
\caption{\textbf{In-genre arms of the unified checkpoint} (WER \%, clean and
10\,dB) on de-contaminated Fisher and AgentCalls.
Parentheses give $\Delta$WER relative to the no-context floor. \textbf{[D]}
marks a deployable arm, \textbf{bold} marks the lowest WER overall per column,
and \underline{underline} marks the best deployable arm. Hypothesis arms feed
back the recognizer's own transcript (raw prompt or tuned adaptor), and shallow
fusion biases decoding with the GT or HWM entity inventory.}
\label{tab:main}
\scriptsize
\setlength{\tabcolsep}{0.4pt}
\newcommand{\pc}[1]{{\tiny\,(#1)}}
\begin{tabular}{lcccc}
\toprule
 & \multicolumn{2}{c}{Fisher} & \multicolumn{2}{c}{AgentCalls} \\
\cmidrule(lr){2-3}\cmidrule(lr){4-5}
Arm & clean & 10\,dB & clean & 10\,dB \\
\midrule
No context (floor)          & 10.40 & 14.14 & 12.00 & 22.93 \\
Raw hypothesis text \textbf{[D]} & 10.51 & 14.01 & 13.25 & 24.36 \\
Adapted hypothesis text \textbf{[D]} & 11.64 & 13.95 & 12.74 & 23.00 \\
Shallow fusion, HWM inv.\ \textbf{[D]} & 10.29 & 14.06 & 11.93 & 22.90 \\
\midrule
Raw prompt text, GT         & \phantom{0}9.15 & 12.11 & 11.87 & 20.64 \\
Shallow fusion, GT inv.     & 10.28 & 14.05 & 11.88 & 22.69 \\
GT-store memory     & \phantom{0}8.94 & 12.04 & 11.57 & 21.51 \\
Tuned text, GT               & \phantom{0}8.35 & 11.20 & \textbf{10.54} & 19.65 \\
Joint mem$+$text, GT        & \phantom{0}\textbf{8.32} & \textbf{11.11} & 11.21 & \textbf{19.38} \\
\midrule
Retrieved, GT store         & \phantom{0}9.14\pc{$-$1.26} & 12.05\pc{$-$2.09} & 11.42\pc{$-$0.58} & 21.37\pc{$-$1.56} \\
HWM \textbf{[D]} & \phantom{0}\underline{9.04}\pc{$-$1.36} & \underline{12.07}\pc{$-$2.07} & \underline{11.28}\pc{$-$0.72} & \underline{21.94}\pc{$-$0.99} \\
\bottomrule
\end{tabular}
\end{table}

\textbf{HWM is the deployable result.} With the store built
entirely from the system's own hypotheses, HWM reduces Fisher WER from
10.40 to 9.04 clean ($-1.36$) and from 14.14 to 12.07 at 10\,dB
($-2.07$); on AgentCalls it reduces 12.00 to 11.28 ($-0.72$) and 22.93
to 21.94 ($-0.99$, all conversation-level $p<0.001$).
On clean AgentCalls, HWM is significantly below GT-store ($11.28$ vs.\ $11.57$,
$\Delta{=}-0.29$, 95\% CI $[-0.51,-0.06]$, $p{=}0.013$), because the GT store
holds every prior entity indiscriminately whereas HWM writes a leaner,
mostly-spoken store. All cells run with $\tau_w{=}1$, yet write precision
(against reference $Ext(\cdot)$ terms) remains $0.94$ clean / $0.90$ at 10\,dB
on Fisher and $0.90$ / $0.80$ on AgentCalls (recall $0.20$ / $0.74$ clean;
Fisher recall is bounded by the 32-entry store against $\sim$280 GT
entities/conv).

\textbf{Hypothesis-text feedback is not reliably beneficial
(Table~\ref{tab:main}).} Neither text route improves significantly over the
floor. Raw feedback degrades AgentCalls ($12.00\!\to\!13.25$ clean,
$22.93\!\to\!24.36$ at 10\,dB), while adapted hypothesis text degrades Fisher
clean ($10.40\!\to\!11.64$, the largest regression at $+11.9\%$ relative) and
AgentCalls clean ($12.00\!\to\!12.74$).

\textbf{Shallow fusion recovers little of the memory gain
(Table~\ref{tab:main}).} Tuned shallow fusion changes WER from the floor by
only $-0.12/-0.09$ on Fisher and $-0.12/-0.24$ on AgentCalls with the GT
inventory ($-0.11/-0.08$ and $-0.07/-0.03$ with the HWM inventory), versus
$-1.36/-2.07$ and $-0.72/-0.99$ for HWM. The learned soft-token read pathway
accounts for most of the improvement.

\textbf{Channel vs.\ content: fixed-entity scoring and matched-content text.}
On a single shared ground-truth entity set per conversation (fixing word
positions across all arms), HWM lowers B-WER on Fisher ($6.67\!\to\!5.97$
clean; $10.07\!\to\!9.26$ 10\,dB) and AgentCalls ($11.37\!\to\!11.10$ clean;
$24.10\!\to\!23.76$ 10\,dB), lowers complementary U-WER ($11.64\!\to\!10.06$
Fisher clean; $12.21\!\to\!11.35$ AgentCalls clean), and raises repeat-mention
entity accuracy ($93.6\!\to\!94.9\%$ Fisher clean; $79.9\!\to\!81.1\%$
AgentCalls 10\,dB). Thus memory acts as a conversation-level conditioner
rather than only a lexical biaser. Moreover, feeding HWM's exact injected
entries as tuned prompt text (Table~\ref{tab:ablations}) yields $10.52/14.33$
on Fisher ($\approx$floor) and $14.82/25.00$ on AgentCalls (worse than floor),
confirming that the latent memory channel—not merely the entity list—drives
the gain. While GT tuned text is the strongest offline in-domain reference
(Fisher $8.35$, AgentCalls clean $10.54$), it weakens off-genre ($3\%$ WERR on
TEDLIUM vs.\ $13\%$ for HWM) and regresses in streaming.

\textbf{Learned retrieval and 128-entry store behavior.} In Table~\ref{tab:main},
retrieval from a 32-entry GT store ($K{=}32$) yields $9.14/12.05$ on Fisher
and $11.42/21.37$ on AgentCalls. Evaluating the 128-entry configuration directly
(Table~\ref{tab:ablations}), HWM reaches $9.10/12.12$ on Fisher and
$11.28/21.86$ on AgentCalls, and retrieval from a 128-candidate pool (with 96
distractors) stays close to GT-store ($9.20/12.27$ Fisher, $11.23/21.56$
AgentCalls). Under the 128-entry store, capacity is reached on 60.2\% of
Fisher utterances ($\sim$155 evictions/call, 17\% re-mentioned later) versus
$<0.1\%$ on AgentCalls. In the 32-entry run, HWM beats the floor in both the
first and last call quarters (by $1.50$ and $1.10$ WER on Fisher, and $0.44$
and $0.74$ on AgentCalls). Across 32--256 entries on Fisher, rarity, LRFU, and
retrieval-score eviction stay within $0.05$ WER of recency; on a held-out
Fisher dev shard (1,975 utterances), WER spans $9.76$--$10.38$ over
$C{\in}\{32..256\} \times K{\in}\{16..64\}$, with $C{=}32, K{=}32$ ($10.07$)
within $0.31$ of the lowest cell ($9.76$ at $C{=}128, K{=}64$).

\textbf{Extractor choice and multi-utterance decoding (Table~\ref{tab:ablations}).}
Swapping $Ext(\cdot)$ at inference for \texttt{bert-base-NER-uncased}
(adaptors frozen) still helps on Fisher (GT-store $9.44$, HWM $9.84$ vs.\
floor $10.40$) but trails our lexical proxy ($8.94/9.04$), and yields no gain on
AgentCalls ($11.99/12.04$ vs.\ $12.00$) where NER leaves the store empty on
36--60\% of utterances. Finally, decoding each utterance together with
preceding turns' audio ($\le 28$\,s causal prefix on the same frozen TRADE
floor, keeping current-turn tokens) raises WER everywhere ($12.53/15.97$ Fisher,
$14.89/26.38$ AgentCalls; $p<0.001$ worse than both floor and HWM): past
audio reduces substitutions but increases deletions of the final turn.

\begin{table}[t]
\centering
\caption{Controlled ablations on TRADE (WER \%, clean / 10\,dB): past-audio
multi-utterance decoding ($\le$28\,s causal prefix), matched-content tuned
text, BERT-NER swap (clean), and 128-entry / 128-candidate memory. \textbf{Bold}
marks the lowest WER overall per condition; \underline{underline} marks the
best deployable (\textbf{[D]}) arm.}
\label{tab:ablations}
\scriptsize
\setlength{\tabcolsep}{2.0pt}
\begin{tabular}{lcc}
\toprule
Condition & Fisher & AgentCalls \\
\midrule
No context (floor) & 10.40\,/\,14.14 & 12.00\,/\,22.93 \\
Past-audio multi-utterance & 12.53\,/\,15.97 & 14.89\,/\,26.38 \\
HWM entries as tuned text & 10.52\,/\,14.33 & 14.82\,/\,25.00 \\
HWM w/ BERT-NER (clean) & \phantom{0}9.84\,/\,-- & 12.04\,/\,-- \\
\midrule
HWM (128-entry store) \textbf{[D]} & \phantom{0}9.10\,/\,12.12 & \underline{11.28}\,/\,\underline{21.86} \\
Retrieved (128 candidates, 96 dist.) & \phantom{0}9.20\,/\,12.27 & \textbf{11.23}\,/\,\textbf{21.56} \\
HWM (Table~\ref{tab:main}, $C{=}32$) \textbf{[D]} & \textbf{\underline{\phantom{0}9.04}}\,/\,\textbf{\underline{12.07}} & \underline{11.28}\,/\,21.94 \\
\bottomrule
\end{tabular}
\end{table}

\textbf{Co-training and known agent turns.} In Table~\ref{tab:main}, GT joint
matches tuned text on Fisher ($8.32/11.11$ vs.\ $8.35/11.20$; n.s.) and beats
GT-store memory ($p<0.001$). On AgentCalls, unified-checkpoint \emph{agenttext}
(HWM user memory plus known agent turns via tuned text) lowers WER from $11.28$
to $10.60$ clean ($\Delta_{\mathrm{floor}}{=}-1.40$, $p<0.001$) and from $21.94$
to $20.07$ at 10\,dB ($\Delta_{\mathrm{floor}}{=}-2.85$, $p<0.001$); under
streaming, routing agent turns through memory is preferred (Appendix~\ref{sec:app_tables}).

\begin{table}[t]
\centering
\caption{Streaming decoding, Fisher clean (WER \%), chunked encoder at
960\,ms / 640\,ms lookahead. ``Stream-trained'' re-trains the read adaptor
with the chunked encoder.}
\label{tab:streaming}
\footnotesize
\setlength{\tabcolsep}{5pt}
\begin{tabular}{lccc}
\toprule
Arm & offline & 960\,ms & 640\,ms \\
\midrule
No context (floor)              & 10.40 & 15.89 & 16.12 \\
HWM \textbf{[D]}                             & \textbf{9.04} & \textbf{11.28} & \textbf{11.77} \\
\;\;\emph{GT-store memory}        & \emph{8.94}  & \emph{11.01} & \emph{11.65} \\
\;\;\emph{retrieved, GT store}  & \emph{9.14}  & \emph{10.90} & \emph{11.62} \\
\;\;\emph{tuned text (GT)}      & \emph{8.35}  & \emph{8.93}  & \emph{9.31}  \\
\;\;\emph{joint (GT)}           & \emph{8.32}  & \emph{9.12}  & \emph{9.59}  \\
\;\;\emph{stream-trained mem}   & --           & \emph{9.62}  & \emph{10.03} \\
\bottomrule
\end{tabular}
\end{table}

\textbf{The pathways carry over to streaming (Table~\ref{tab:streaming}).} Chunked
streaming adds $+5.49$ to $+5.72$ WER to the offline floor ($10.40\!\to\!15.89/16.12$).
HWM cuts streaming WER by 27.0--29.0\% relative to each streaming floor
($-4.61$ at 960\,ms, $-4.35$ at 640\,ms, $p<0.001$), recovering 76--84\% of the
chunking penalty relative to the $10.40$ offline floor ($11.28/11.77$, still
above offline floor). Two controls
qualify this: a stream-trained read adaptor further improves the GT-store
reference, and tuned text beats GT-store memory by $\sim$2 points by bypassing
weakened streaming acoustics.

\subsection{The unified deployable model: cross-genre generalization}
\label{sec:broad}

\begin{figure}[t]
\centering
\begin{tikzpicture}[font=\scriptsize]
\draw[->] (-0.55,0) -- (-0.55,3.15);
\draw (-0.62,0.0) -- (-0.48,0.0); \node[left,font=\tiny] at (-0.62,0.0) {0};
\draw (-0.62,1.05) -- (-0.48,1.05); \node[left,font=\tiny] at (-0.62,1.05) {10};
\draw (-0.62,2.1) -- (-0.48,2.1); \node[left,font=\tiny] at (-0.62,2.1) {20};
\node[rotate=90,font=\tiny] at (-1.25,1.47) {WERR vs.\ floor (\%)};
\draw[semithick] (-0.55,0) -- (6.3,0);
\fill[loopgreen!45] (0.0,0) rectangle (0.4,1.375);
\node[above,font=\tiny,inner sep=1pt] at (0.2,1.375) {13.1};
\fill[loopgreen!90] (0.46,0) rectangle (0.86,2.835);
\node[above,font=\tiny,inner sep=1pt] at (0.66,2.835) {27.0};
\node[font=\tiny,anchor=north] at (0.43,-0.06) {Fisher};
\fill[loopgreen!45] (1.6,0) rectangle (2.0,0.63);
\node[above,font=\tiny,inner sep=1pt] at (1.8,0.63) {6.0};
\fill[loopgreen!90] (2.06,0) rectangle (2.46,2.446);
\node[above,font=\tiny,inner sep=1pt] at (2.26,2.446) {23.3};
\node[font=\tiny,anchor=north] at (2.03,-0.06) {AgentCalls};
\fill[loopgreen!45] (3.2,0) rectangle (3.6,0.651);
\node[above,font=\tiny,inner sep=1pt] at (3.4,0.651) {6.2};
\fill[loopgreen!90] (3.66,0) rectangle (4.06,0.483);
\node[above,font=\tiny,inner sep=1pt] at (3.86,0.483) {4.6};
\node[font=\tiny,anchor=north] at (3.63,-0.06) {Earn22};
\fill[loopgreen!45] (4.8,0) rectangle (5.2,1.333);
\node[above,font=\tiny,inner sep=1pt] at (5.0,1.333) {12.7};
\fill[loopgreen!90] (5.26,0) rectangle (5.66,1.533);
\node[above,font=\tiny,inner sep=1pt] at (5.46,1.533) {14.6};
\node[font=\tiny,anchor=north] at (5.23,-0.06) {TEDLIUM};
\fill[loopgreen!45] (0.7,3.307) rectangle (1.0,3.518); \node[right,font=\tiny] at (1.02,3.413) {batch};
\fill[loopgreen!90] (2.6,3.307) rectangle (2.9,3.518); \node[right,font=\tiny] at (2.92,3.413) {streaming (640\,ms)};
\end{tikzpicture}
\caption{WERR of HWM over each condition's own
no-context floor (clean speech), batch and 640\,ms streaming, across the
genre-distance ladder.}
\label{fig:everywhere}
\end{figure}
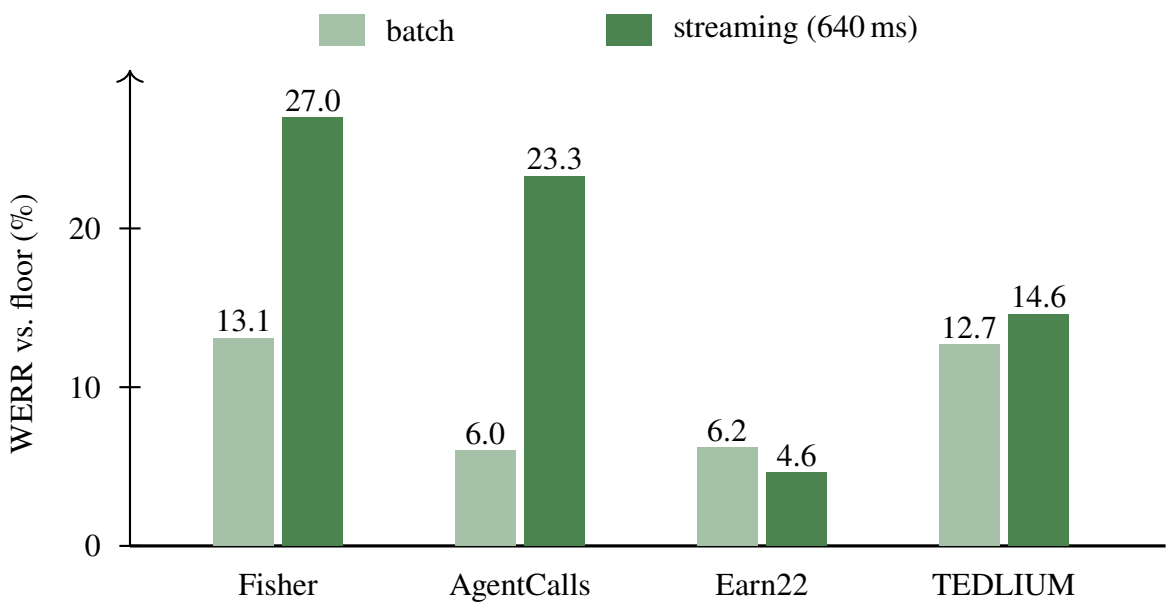

Table~\ref{tab:broad} and Fig.~\ref{fig:everywhere} extend evaluation across the
genre-distance ladder. First, memory helps on every trained genre: on
Earnings22, GT-store beats the floor ($10.62$ vs.\ $11.40$, $p<0.01$), and
HWM reaches $10.69$ (n.s.\ vs.\ GT-store, 95\% CI $[-0.38,+0.23]$). By accent
group, HWM improves both the North-American recording ($8.31\!\to\!7.95$) and
the five non-North-American recordings ($12.28\!\to\!11.47$). On Fisher, entities first spoken by one speaker and repeated by the other
also improve with HWM ($93.7\!\to\!94.6\%$ clean, $90.0\!\to\!91.0\%$ 10\,dB;
same-speaker $93.6\!\to\!95.1\%$, $89.9\!\to\!91.6\%$), providing indirect
support across speakers and accents without isolating pronunciation
normalization. With the 128-entry store, entries already stored and re-spoken
in the current utterance are retrieved with recall $0.998$ clean / $0.995$ at
10\,dB (chance $0.31$ when more than 32 entries compete). Second, on
unseen-genre TEDLIUM, HWM lowers WER significantly ($-0.50$ clean, $-0.71$ at
10\,dB, $-0.89$ at 640\,ms streaming; all $p<0.001$ over 15 talks). Third, on the earlier three-genre merged checkpoint (\emph{joint (HWM+agent)} in
Table~\ref{tab:broad}), co-training HWM user memory with known agent turns
reaches $8.44/11.35$ on Fisher and $10.69/19.23$ on AgentCalls (vs.\
$11.25/21.93$ for that checkpoint's patient-only HWM on AgentCalls; its
agent-text mode reaches $10.88/20.35$), while unified-checkpoint
\emph{agenttext} achieves $10.60/20.07$ (vs.\ $11.28/21.94$).

\begin{table}[t]
\centering
\caption{Genre-distance ladder for the unified checkpoint (WER \%,
clean\,/\,10\,dB). Fisher and AgentCalls are trained-genre splits, Earn22 is
a trained genre with its benchmark eval recordings held out, and TEDLIUM is
excluded from adaptor training. $\star$ $=$ ground-truth context.
\emph{joint (HWM$+$agent)} (merged checkpoint) $=$ HWM plus known agent turns
through tuned text (deployable when agent turns are known). \dag\ marks
GT-only cells, ``--'' $=$ arm undefined on single-stream genres.}
\label{tab:broad}
\scriptsize
\setlength{\tabcolsep}{1.1pt}
\begin{tabular}{lcccc}
\toprule
 & Fisher & AgentCalls & Earn22 & TEDLIUM \\
\midrule
no context           & 10.40\,/\,14.14 & 12.00\,/\,22.93 & 11.40\,/\,13.66 & 3.94\,/\,4.94 \\
HWM \textbf{[D]}                  & \phantom{0}9.04\,/\,12.07 & 11.28\,/\,21.94 & 10.69\,/\,13.36 & 3.44\,/\,4.23 \\
GT-store mem$\star$    & \phantom{0}8.94\,/\,12.04 & 11.57\,/\,21.51 & 10.62\,/\,13.22 & 3.39\,/\,4.29 \\
retrieved$\star$     & \phantom{0}9.14\,/\,12.05 & 11.42\,/\,21.37 & 10.72\,/\,13.36 & 3.42\,/\,4.31 \\
tuned text$\star$    & \phantom{0}8.35\,/\,11.20 & 10.54\,/\,19.65 & 10.23\dag/12.55\dag & 3.84\dag/4.74\dag \\
joint (GT)$\star$     & \phantom{0}8.32\,/\,11.11 & 11.21\,/\,19.38 & 10.01\dag/12.15\dag & 3.28\dag/4.07\dag \\
joint (HWM$+$agent) \textbf{[D]} & \phantom{0}8.44\,/\,11.35 & 10.69\,/\,19.23 & --~/~-- & --~/~-- \\
\bottomrule
\end{tabular}
\end{table}

\subsection{Cross-backbone reproduction: a public frozen recognizer}
\label{sec:crosssub}

We show the method generalizes across speech--LLMs by instantiating the same
interface on Canary-Qwen-2.5B, a public NeMo speech--LLM with a FastConformer
encoder, Qwen3-1.7B, and released LoRA, kept entirely frozen. Only the 3.2M
read adaptor and 1.3M retrieval head are trained, while the tokenizer, data
pipeline, decoder, and native CE objective all differ from TRADE.
Canary-Qwen is trained offline-only (no streaming mode), and injecting text
context causes catastrophic insertion-heavy failure across a four-variant
prompt sweep, leaving no viable text channel to tune; we therefore evaluate
the full offline read--retrieve--write ladder (Table~\ref{tab:crosssub}).

On Fisher, AgentCalls, and TEDLIUM, Read, Retr., and HWM all significantly
outperform the floor under paired bootstrap ($p<0.01$ at both conversation/talk
and utterance level). On Fisher, HWM matches GT-store read ($p=0.28$ clean,
$p=0.84$ 10\,dB); on AgentCalls, HWM retains roughly half of the read gain
($2.24/4.48$ clean, $3.26/6.89$ 10\,dB). On TEDLIUM, HWM lowers WER from
3.91 to 3.43 clean and from 5.00 to 4.55 at 10\,dB. Earnings22 is a weak
boundary case: point estimates improve slightly ($11.02\!\to\!10.89$ clean,
$13.55\!\to\!13.44$ 10\,dB), but recording-level CIs ($n{=}6$) cross zero
($p{=}0.09$--$0.24$, and HWM 10\,dB is also n.s.\ at utterance level, $p{=}0.14$).

\begin{table}[t]
\centering
\caption{\textbf{Cross-backbone reproduction} on frozen Canary-Qwen-2.5B
(WER \%). Read $=$ GT-store soft tokens, Retr.\ $=$ retrieval from the GT
store, HWM \textbf{[D]} $=$ hypothesis-written memory, and $\Delta_{\mathrm{HWM}}$
shows HWM$-$Floor with conversation/recording-level 95\% bootstrap CIs
(\textbf{*} indicates $p<0.01$). Bold marks the lowest WER in each row.}
\label{tab:crosssub}
\scriptsize
\setlength{\tabcolsep}{1.5pt}
\begin{tabular}{llccccc}
\toprule
Genre & Cond. & Floor & Read & Retr. & HWM [D] & $\Delta_{\mathrm{HWM}}$ (95\% CI) \\
\midrule
Fisher       & clean  & \phantom{0}9.96 & \phantom{0}7.65 & \phantom{0}7.69 & \textbf{\phantom{0}7.59} & $-2.37^*\,[-2.89,-1.94]$ \\
             & 10\,dB & 16.61 & 11.35 & \textbf{11.17} & 11.34 & $-5.27^*\,[-6.05,-4.57]$ \\
AgentCalls   & clean  & 13.94 & \phantom{0}9.46 & \textbf{\phantom{0}9.45} & 11.70 & $-2.24^*\,[-3.05,-1.72]$ \\
             & 10\,dB & 26.49 & 19.60 & \textbf{19.56} & 23.23 & $-3.26^*\,[-4.20,-2.44]$ \\
\midrule
TEDLIUM      & clean  & \phantom{0}3.91 & \phantom{0}3.29 & \textbf{\phantom{0}3.27} & 3.43 & $-0.48^*\,[-0.91,-0.07]$ \\
             & 10\,dB & \phantom{0}5.00 & \phantom{0}4.48 & \textbf{\phantom{0}4.38} & 4.55 & $-0.45^*\,[-0.79,-0.16]$ \\
Earnings22   & clean  & 11.02 & \textbf{10.84} & 10.90 & 10.89 & $-0.14\phantom{^*}\,[-0.26,+0.03]$ \\
             & 10\,dB & 13.55 & 13.38 & \textbf{13.17} & 13.44 & $-0.11\phantom{^*}\,[-0.24,+0.07]$ \\
\bottomrule
\end{tabular}
\end{table}

\section{Limitations}
\label{sec:limits}
Most experiments use one primary backbone (TRADE) and proprietary data
(AgentCalls), although the full read--retrieve--write ladder transfers to
public Canary-Qwen-2.5B on Fisher, AgentCalls, and TEDLIUM, with Earnings22 a
weak boundary case (\S\ref{sec:crosssub}). Reported results come from a single
training run per backbone (uncertainty quantified via conversation/recording-level
paired bootstrap); measuring multi-seed training variance, testing noisy
streaming, and isolating pronunciation adaptation from lexical recurrence
remain future work.

\paragraph{Write and eviction limitations.} HWM cannot store an entity that the
recognizer never decodes, and systematically misrecognized terms may pass a
repetition gate. Because capacity is recency-capped ($C{=}32$ or $128$),
frequent older terms can be evicted by newer writes (17\% of evicted Fisher
entries at $C{=}128$ recur later); confidence-aware writes, entity
consolidation, or acoustic payloads are left to future work.

\paragraph{Data and ethics.} AgentCalls contains sensitive agent--patient
speech and is proprietary. We report only aggregate metrics and no transcript
examples. Stores are scoped to one conversation and discarded afterward.
\section{Conclusion}
Conversational ASR is open-world: salient entities cannot be enumerated in
advance. In our closed loop, context is reliable when acoustically grounded
and injected through a learned pathway. Feeding hypotheses or matched entity
lists back as text fails or degrades WER, and past-audio multi-utterance
decoding increases deletions on long prefixes, whereas HWM improves over the
no-context floor across batch, streaming, noise, unseen-genre TEDLIUM, and
public Canary-Qwen-2.5B with at most 7.7M trained parameters. The contribution
is a recognizer-agnostic read--retrieve--write interface for any frozen
speech--LLM exposing the embedding and native-loss interface of
\S\ref{sec:method}.

\bibliography{references}

\FloatBarrier
\appendix

\section{Experimental Setup Details}
\label{sec:app_setup}

The design crosses four axes. The spine is context availability, running from
ground-truth context through retrieval from a ground-truth-written store to a
fully hypothesis-written memory (HWM), which operationalizes the paper's
question of what survives when ground truth is gone. The second axis is
channel, where prompt text, tuned text, soft-token memory, and shallow fusion
separate text-vs-latent from trained-vs-untrained injection. The third is
generalization, a genre-distance ladder from held-out splits of trained genres
to a genre absent from adaptor training, each clean and under noise, in batch
and streaming decode. The fourth is substrate, whether the method carries to
other open speech-LLMs, which we test by porting it unchanged to
Canary-Qwen-2.5B (\S\ref{sec:crosssub}).

\subsubsection{Data:} Training uses a diverse six-genre mix. Three genres contribute
ground-truth prior-turn context, namely Fisher conversational telephone
speech \cite{cieri2004fisher}, a corpus of real agent--patient telephone calls,
and conversational web video drawn from YODAS \cite{li2023yodas}. Three
public corpora are used with preceding-segment context instead, namely
Earnings22 earnings calls \cite{delrio2022earnings22}, GigaSpeech \cite{chen2021gigaspeech}, and AMI meetings \cite{carletta2005ami}.
Evaluation spans a genre-distance ladder. The first rung holds out splits of
trained conversational genres, with held-out Fisher conversations and a
held-out set of real agent--patient calls drawn from a different deployment
than training (disjoint collection, separately transcribed), a within-genre
distribution shift. The second rung is Earnings22, in-genre but with its
benchmark eval recordings held out of training. The third rung is TEDLIUM
\cite{hernandez2018tedlium3}, a genre held entirely out of adaptor training and
the true cross-genre transfer probe.
Each is tested clean and with additive noise at 10\,dB SNR, deterministic per
utterance so all systems see identical audio.
We label the two conversational
evaluation splits ``Fisher'' (78 conversations, 12,000 utterances, 12.71\,h)
and ``AgentCalls'' (582 calls, 16,000 utterances, 14.95\,h) below.\footnote{An earlier,
narrower three-genre mix (Fisher, real agent--patient calls, conversational
web video) did not transfer out-of-genre. On Earnings22 the memory channel sat
at the no-context floor (GT-store 11.25 vs.\ floor 11.40 clean), recovering none
of the gain it achieves in-genre. Broadening the mix removes this, so we treat
training breadth as a design knob, not a central claim.}

\subsubsection{Arms:} Every condition is bracketed below by a no-context floor and above
by GT-store references. The arms are no
context (the frozen recognizer alone, the floor), text context (ground-truth
prior turns injected as decoder prompt text, capped at the 200-token training
window), tuned text (the parameter-matched trained text channel of \S\ref{sec:compose}, the
control that isolates channel from training budget), GT-store memory (the read
pathway fed exactly the entities extracted from ground-truth prior-turn
context, with no write or retrieval errors, the best-case ground-truth entity
store), retrieved (the head selects up to $K{=}32$ from the
ground-truth-written store, isolating retrieval error alone), and HWM
(the full closed loop of \S\ref{sec:selfwrites}, with write and retrieval errors both live). As
an external baseline, shallow fusion applies trie-based decode-time biasing
\cite{zhao2019shallow} over the same inventories as the memory arms, with one
boosted token per trie match. Its weight was swept over $w{\in}\{2,4,6,8\}$ on
Fisher ($w{=}2$ selected).

\subsubsection{Deployability:} We call an arm deployable if it consumes no ground truth
the system would lack at inference. Deployable is therefore a family of five,
not one row. Hypothesis text feeds the system's own transcript back as
prompt context. HWM is the closed loop of \S\ref{sec:selfwrites}. Hypothesis
tuned text routes the same transcript through the tuned-text channel
instead. The last two are agent-augmented joints, which keep HWM
for the user side and fold in a voice agent's own turns, either
through the memory store or through the tuned-text channel. The ground-truth arms (text context, tuned
text, GT-store memory, retrieved) are references, not deployment candidates. Of the
family, the two hypothesis-text routes never beat the no-context floor and
poison off-genre (Table~\ref{tab:main}). HWM is the universal
member, available in every setting. The agent-augmented joints exist only
where an agent-side channel is legitimately known, as in voice agents and
two-channel calls. Tables mark the deployable arm under evaluation \textbf{[D]}.

\subsubsection{Metrics and Significance:} We report WER and, for memory arms, the
fraction of the GT-store gain retained,
$(\mathrm{WER}_{\mathrm{floor}}-\mathrm{WER})/(\mathrm{WER}_{\mathrm{floor}}-\mathrm{WER}_{\mathrm{GT}})$. Pairwise claims on our main stack are tested with a paired bootstrap
resampled at the conversation or recording level (10k resamples, identical
audio across arms), and ``parity'' means the 95\% CI of the WER difference
crosses zero. The cross-backbone comparisons of \S\ref{sec:crosssub} and
the hypothesis-text arms of Table~\ref{tab:main} use utterance-level
resampling (conversation-level CIs are also reported for Table~\ref{tab:crosssub}).

\subsubsection{Training:} Unless noted in Table~\ref{tab:taxonomy}, results use a single unified checkpoint trained on the
six-genre mix, with read memory, retrieval head, and tuned text co-trained and
merged. Tables~\ref{tab:main} and~\ref{tab:streaming}
report its in-genre behaviour (Fisher, AgentCalls) and Table~\ref{tab:broad} the
full genre-distance ladder. The components are trained in stages. The read adaptor
trains for 8k steps (frozen base, lr $5{\cdot}10^{-4}$). The retrieval head trains for
4k steps on top of the frozen read pathway, with candidate pools of each
utterance's own context entities plus cross-sample distractors ($\approx$60 entries) and white-noise augmentation on half the utterances. The
tuned-text control trains its 3.2M residual adaptor on the prompt-text context
embeddings (zero-initialized, hence an exact no-op at start) under the
identical recipe, with the same init, conversational mix, noise augmentation,
steps, and learning rate, isolating training budget from channel. The joint
model co-trains both adaptors for 4k further steps from their merged weights.
Each stage takes roughly three hours on one 8$\times$H200 node. Decoding is offline
transducer--LLM score fusion in all arms unless noted, and a dedicated
streaming evaluation with a chunked encoder (Table~\ref{tab:streaming}) shows the same pathways
carry over to low-latency decoding.

\section{De-contamination Details}
\label{sec:app_decon}
Fisher: train shards 0--962, eval shards 964--969, zero overlap. AgentCalls: a
separate real-call collection, byte-disjoint from the training split, both
verified. On AgentCalls clean, the three-genre merged checkpoint's patient-only
HWM control (11.25) reproduces the pre-merge standalone three-genre HWM model
(11.31), confirming the merge is inert on the memory path (distinct from the
six-genre unified checkpoint's 11.28 in Table~\ref{tab:main}).

\section{Supplementary Tables}
\label{sec:app_tables}

\begin{table}[t]
\centering
\caption{\textbf{Tuned shallow-fusion baseline} (WER \%). The original run
labels are shown in parentheses. The logged \texttt{bias\_store} arm is
retained for completeness; it is numerically identical to
\texttt{bias\_oracle} in all four cells. Table~\ref{tab:main} reports the two
inventory conditions with clear inference-time interpretations: ground-truth
inventory and hypothesis-written inventory. \textbf{[D]} marks the deployable
condition.}
\label{tab:app_shallowfusion}
\scriptsize
\setlength{\tabcolsep}{1.6pt}
\begin{tabular}{lcccc}
\toprule
 & \multicolumn{2}{c}{Fisher} & \multicolumn{2}{c}{AgentCalls} \\
\cmidrule(lr){2-3}\cmidrule(lr){4-5}
Arm & clean & 10\,dB & clean & 10\,dB \\
\midrule
No context (floor) & 10.40 & 14.14 & 12.00 & 22.93 \\
Shallow fusion, GT inventory (\texttt{bias\_oracle})
  & 10.28 & 14.05 & 11.88 & 22.69 \\
Shallow fusion, HWM inventory \textbf{[D]} (\texttt{bias\_selfwr})
  & 10.29 & 14.06 & 11.93 & 22.90 \\
Shallow fusion, store inventory (\texttt{bias\_store})
  & 10.28 & 14.05 & 11.88 & 22.69 \\
GT-store memory (reference)
  & \phantom{0}8.94 & 12.04 & 11.57 & 21.51 \\
\bottomrule
\end{tabular}
\end{table}

The shallow-fusion point estimates remain close to the no-context floor.
Ground-truth-inventory biasing improves absolute WER by
0.09--0.24, while hypothesis-written-inventory biasing improves it by
0.03--0.11. In contrast, the learned HWM route improves the same cells by
0.72--2.07 WER. This controlled comparison uses matched entity inventories
but changes the injection mechanism, isolating the benefit of the learned
soft-token read from the benefit of an entity list alone.

\begin{table}[t]
\centering
\caption{\textbf{Hypothesis-derived context routes} (WER \%). The same
hypothesis-derived content is injected as raw prompt text, through the
tuned-text adaptor, or as memory soft tokens (HWM). \textbf{[D]} marks the
deployable memory arm.}
\label{tab:app_selftext}
\footnotesize
\setlength{\tabcolsep}{2.4pt}
\begin{tabular}{lcccc}
\toprule
 & \multicolumn{2}{c}{Fisher} & \multicolumn{2}{c}{AgentCalls} \\
\cmidrule(lr){2-3}\cmidrule(lr){4-5}
Hypothesis route & clean & 10\,dB & clean & 10\,dB \\
\midrule
No context (floor)        & 10.40 & 14.14 & 12.00 & 22.93 \\
Raw prompt text           & 10.51 & 14.01 & 13.25 & 24.36 \\
Tuned-text adaptor        & 11.64 & 13.95 & 12.74 & 23.00 \\
HWM \textbf{[D]}          & \textbf{9.04} & \textbf{12.07} & \textbf{11.28} & \textbf{21.94} \\
\bottomrule
\end{tabular}
\end{table}

\begin{table}[t]
\centering
\caption{Biased-word / unbiased-word decomposition, AgentCalls.
B-WER is computed over each arm's \emph{own} entity inventory (the 200-token window
for text, the entity list or store the memory arm received). Cells show the
no-context floor re-scored on the same word set $\to$ the arm. Memory biases
entities \emph{and} improves the rest, while text mostly biases.}
\label{tab:app_bwer}
\scriptsize
\setlength{\tabcolsep}{2.2pt}
\begin{tabular}{lcccc}
\toprule
 & \multicolumn{2}{c}{clean} & \multicolumn{2}{c}{10\,dB} \\
\cmidrule(lr){2-3}\cmidrule(lr){4-5}
Arm & B-WER & U-WER & B-WER & U-WER \\
\midrule
Text context   & 9.58\,$\to$\,6.52  & 12.37 & 24.18\,$\to$\,15.92 & 21.06 \\
GT-store memory  & 9.78\,$\to$\,7.72  & 10.95 & 24.71\,$\to$\,21.22 & 20.39 \\
Retrieved      & 9.34\,$\to$\,8.04  & 10.97 & 23.52\,$\to$\,21.17 & 20.61 \\
\midrule
No context     & --                 & 12.27 & --                  & 22.86 \\
\bottomrule
\end{tabular}
\end{table}

On a single shared ground-truth entity set per conversation (scoring all arms
over identical word positions), HWM lowers B-WER on Fisher ($6.67\!\to\!5.97$
clean, $10.07\!\to\!9.26$ 10\,dB) and AgentCalls ($11.37\!\to\!11.10$ clean,
$24.10\!\to\!23.76$ 10\,dB), and lowers complementary U-WER on Fisher clean
($11.64\!\to\!10.06$) and AgentCalls ($12.21\!\to\!11.35$ clean,
$22.54\!\to\!21.34$ 10\,dB). Repeat-mention entity accuracy improves from
$93.6\%$ to $94.9\%$ on Fisher clean ($90.0\!\to\!91.4\%$ 10\,dB) and from
$92.6\%$ to $93.5\%$ on AgentCalls clean ($79.9\!\to\!81.1\%$ 10\,dB).

\begin{table}[t]
\centering
\caption{Why grounding matters: retrieval-head training with all context
entities as positives vs.\ only transcript-spoken entities. Recall@32 on
unseen conversations (in-domain data).}
\label{tab:app_grounding}
\footnotesize
\begin{tabular}{lcc}
\toprule
Positive set & steps to plateau & recall@32 \\
\midrule
All context entities      & $>$6000 (stalls) & 0.63 (chance: 0.53) \\
Spoken entities only      & $\sim$850        & 0.99 \\
\bottomrule
\end{tabular}
\end{table}

\begin{table}[t]
\centering
\caption{Memory-budget ablations (inference-time, GT-store read, clean).
\emph{Length of memory} $=$ store entries injected (one soft token each), and
\emph{extraction length} $=$ subword tokens kept per entity. Fisher column
uses the six-genre read-only \texttt{m1gen\_broad\_clean} checkpoint (8.82 at
32 entries vs.\ 8.94 for the co-trained unified checkpoint in
Table~\ref{tab:main}); AgentCalls column uses the earlier three-genre
\texttt{m1gen\_oracle\_memory} checkpoint. Both adaptors were trained at 32
entries / 8 subwords ($\star$). Held-out Fisher dev shard 970 HWM sweep over
cap $\{32..256\} \times K \{16..64\}$ spans 9.76--10.38 WER ($C{=}32, K{=}32$ at
10.07; $C{=}128, K{=}64$ at 9.76).}
\label{tab:app_lenablation}
\footnotesize
\setlength{\tabcolsep}{4pt}
\begin{tabular}{lcc}
\toprule
 & Fisher clean & AgentCalls clean \\
\midrule
\multicolumn{3}{l}{\emph{Length of memory} (entries, 8 subwords)} \\
\;\;4   & 9.96 & 11.36 \\
\;\;8   & 9.46 & 11.13 \\
\;\;16  & 9.04 & 10.73 \\
\;\;32$^\star$ & 8.82 & \textbf{10.64} \\
\;\;64  & \textbf{8.73} & 10.91 \\
\midrule
\multicolumn{3}{l}{\emph{Extraction length} (subwords, 32 entries)} \\
\;\;2   & 8.83 & \textbf{10.60} \\
\;\;4   & 8.82 & 10.64 \\
\;\;8$^\star$ & 8.82 & 10.64 \\
\;\;12  & 8.82 & 10.64 \\
\;\;16  & 8.82 & 10.64 \\
\bottomrule
\end{tabular}
\end{table}

\begin{table}[t]
\centering
\caption{Agent-driven hybrid, AgentCalls (WER \% and $\Delta$ vs.\ floor, clean
and 10\,dB). Top block: unified six-genre checkpoint (\texttt{agenttext} uses
HWM user memory plus known agent turns via tuned text, paired against Table~\ref{tab:main}'s
floor $12.00/22.93$ and GT-store $11.57/21.51$). Bottom block: earlier
three-genre merged/single-head checkpoints (\texttt{merged\_selfwrite\_ctxtune},
\texttt{m1gen\_oracle\_memory}, \texttt{m6\_ctxtune}).}
\label{tab:app_agenthybrid}
\scriptsize
\setlength{\tabcolsep}{2.5pt}
\begin{tabular}{lcccc}
\toprule
 & \multicolumn{2}{c}{clean} & \multicolumn{2}{c}{10\,dB} \\
\cmidrule(lr){2-3}\cmidrule(lr){4-5}
Arm & WER & $\Delta_{\mathrm{floor}}$ & WER & $\Delta_{\mathrm{floor}}$ \\
\midrule
\multicolumn{5}{l}{\emph{Unified six-genre checkpoint}} \\
No context (floor) & 12.00 & -- & 22.93 & -- \\
HWM (patient) & 11.28 & $-$0.72 & 21.94 & $-$0.99 \\
\;\;$+$ agent as tuned text (\texttt{agenttext}) & \textbf{10.60} & \textbf{$-$1.40} & \textbf{20.07} & \textbf{$-$2.85} \\
\emph{GT-store memory (ref)} & \emph{11.57} & \emph{$-$0.43} & \emph{21.51} & \emph{$-$1.42} \\
\midrule
\multicolumn{5}{l}{\emph{Earlier three-genre checkpoints}} \\
HWM (patient, merged) & 11.25 & $-$0.75 & 21.93 & $-$1.00 \\
\;\;$+$ agent in memory (merged) & \textbf{10.79} & \textbf{$-$1.21} & 20.72 & $-$2.21 \\
\;\;$+$ agent as tuned text (merged) & 10.88 & $-$1.12 & \textbf{20.35} & \textbf{$-$2.58} \\
\emph{GT-store memory (3G ref)} & \emph{10.64} & \emph{$-$1.36} & \emph{20.40} & \emph{$-$2.53} \\
\emph{tuned text, full GT (3G ref)} & \emph{10.24} & \emph{$-$1.76} & \emph{19.08} & \emph{$-$3.85} \\
\bottomrule
\end{tabular}
\end{table}

\begin{table}[t]
\centering
\caption{Fisher speaker split (WER \%, clean). One speaker is scored
hypothesis-written; the other is treated as known (GT-store). ``\%g'' $=$ \% of the
GT-store gain retained.}
\label{tab:app_fishersplit}
\footnotesize
\setlength{\tabcolsep}{5pt}
\begin{tabular}{lcc}
\toprule
Arm & WER & \%g \\
\midrule
No context (floor)                          & 10.65 & -- \\
HWM only (long-form)                        & \textbf{9.20} & \textbf{89} \\
\;\;$+$ other speaker as GT             & 9.14 & 93 \\
\emph{GT-store memory, both speakers (ref)}   & \emph{9.02} & \emph{100} \\
\bottomrule
\end{tabular}
\end{table}

\section{Additional Analyses}
\label{sec:app_analyses}

\begin{table}[t]
\centering
\caption{WER by within-call quartile (offline, clean). $\Delta$ $=$ Q4$-$Q1;
negative $=$ improves as the call proceeds.}
\label{tab:app_quartile}
\footnotesize
\setlength{\tabcolsep}{3pt}
\begin{tabular}{lcccccc}
\toprule
 & \multicolumn{3}{c}{Fisher} & \multicolumn{3}{c}{AgentCalls} \\
\cmidrule(lr){2-4}\cmidrule(lr){5-7}
Arm & Q1 & Q4 & $\Delta$ & Q1 & Q4 & $\Delta$ \\
\midrule
No context (floor) & 9.94 & 10.90 & $+$0.96 & 12.87 & 12.57 & $-$0.30 \\
Tuned text (GT)    & 7.83 & 8.62  & $+$0.79 & 10.76 & 10.89 & $+$0.13 \\
GT-store memory    & 8.30 & 9.72  & $+$1.41 & 12.83 & 11.73 & $-$1.10 \\
Retrieved          & 8.29 & 9.76  & $+$1.46 & 12.52 & 11.74 & $-$0.78 \\
HWM                & 8.44 & 9.80  & $+$1.35 & 12.43 & 11.83 & $-$0.60 \\
Joint              & 7.92 & 8.48  & $+$0.56 & 12.64 & 10.72 & $-$1.92 \\
\bottomrule
\end{tabular}
\end{table}

\begin{table}[t]
\centering
\caption{WER by entity recurrence (offline, clean). Repeat $=$ utterance
contains a previously seen entity (48.3\% of Fisher utterances, 17.2\% of
AgentCalls); first $=$ entities present, none seen before; none $=$ no entity.}
\label{tab:app_recurrence}
\footnotesize
\setlength{\tabcolsep}{3pt}
\begin{tabular}{lcccccc}
\toprule
 & \multicolumn{3}{c}{Fisher} & \multicolumn{3}{c}{AgentCalls} \\
\cmidrule(lr){2-4}\cmidrule(lr){5-7}
Arm & repeat & first & none & repeat & first & none \\
\midrule
No context (floor) & 9.14 & 10.74 & 31.54 & 8.55 & 11.60 & 18.40 \\
Tuned text (GT)    & 7.61 & 9.11  & 18.86 & 7.02 & 10.65 & 15.45 \\
GT-store memory    & 8.12 & 9.72  & 20.69 & 8.33 & 11.56 & 16.46 \\
Retrieved          & 8.39 & 9.62  & 20.80 & 8.15 & 11.42 & 16.32 \\
HWM                & 8.24 & 9.70  & 20.89 & 7.69 & 11.22 & 16.87 \\
Joint              & 7.57 & 9.25  & 18.40 & 8.24 & 11.43 & 14.99 \\
\bottomrule
\end{tabular}
\end{table}

\begin{table}[t]
\centering
\caption{Earnings22 by accent group (offline, clean, unified checkpoint).
North American $=$ 1 recording, 607 utterances; non-North-American accents $=$ 5
recordings, 2{,}134 utterances.}
\label{tab:app_accent}
\scriptsize
\setlength{\tabcolsep}{3pt}
\begin{tabular}{lcc}
\toprule
Arm & North American & Non-North-American accents \\
\midrule
No context (floor) & 8.31 & 12.28 \\
Tuned text (GT)    & 6.90 & 11.18 \\
GT-store memory    & 7.89 & 11.40 \\
Retrieved          & 7.86 & 11.54 \\
HWM \textbf{[D]}   & 7.95 & 11.47 \\
Joint              & 6.85 & 10.90 \\
\bottomrule
\end{tabular}
\end{table}

\begin{table}[t]
\centering
\caption{Decode cost, AgentCalls (mean seconds per utterance,
unified checkpoint). Memory arms match the no-context floor.}
\label{tab:app_decodecost}
\footnotesize
\begin{tabular}{lcc}
\toprule
Arm & offline clean & streaming 640\,ms \\
\midrule
No context (floor) & 0.122 & 0.200 \\
HWM                & 0.124 & 0.197 \\
GT-store memory    & 0.125 & 0.203 \\
Retrieved          & 0.125 & 0.205 \\
Joint              & 0.129 & 0.215 \\
\bottomrule
\end{tabular}
\end{table}

\subsection{Beyond Lexical Entities}

Because each entry is injected as a soft token in the LLM embedding space
(Eq.~\ref{eq:read}) rather than as a token id or lexicon entry, the payload
need not be a word's canonical spelling. The same pathway could carry how a
speaker realizes a term by deriving an entry from the speaker's acoustics, for
example a pooled encoder embedding of the spoken token. Within a conversation,
this could let the recognizer retain an idiosyncratic pronunciation that a
fixed lexicon misses. Note that the query side is already acoustic. Retrieval
is conditioned on how the current utterance sounds, suggesting the query may
tolerate moderate pronunciation variation when matching text-derived payloads,
though isolating this effect experimentally remains future work. What remains
future work is also the payload side, storing an
acoustic representation of an earlier realization, and an evaluation that
isolates pronunciation adaptation from lexical repetition, for example by
stratifying results by accent or by repeated-entity occurrences. As preliminary
support for the query-side tolerance, the memory arms improve both the North
American recording and the five non-North-American-accent recordings of
Earnings22 (Table~\ref{tab:app_accent}).

\subsection{Budgets and Architectural Ablations}

Store length helps monotonically in-domain (Table~\ref{tab:app_lenablation}; Fisher
$9.96\!\to\!8.73$ from 4 to 64 entries) but saturates on AgentCalls at
the trained budget of 32, where 64 entries admit genre-mismatched distractors
and slightly regress (10.64 vs.\ 10.91). Extraction length saturates by 2--4
subwords. Four negative results are instructive. A mean-pooled utterance query
stalls training, so entity matching is local in time and compositional in
subwords. A confidence threshold on calibrated scores reduces accuracy once
grounded top-$K$ selection works. An LLM hidden-state retrieval key adds
nothing, with its mixing weight converging to zero. Finally,
zeroed-but-attended memory positions must be removed at decode, since
leaving them visible costs up to 7 WER points and can masquerade as a retrieval failure.

\end{document}